\pdfoutput=1

\documentclass[10pt,twocolumn,letterpaper]{article}

\usepackage[pagenumbers]{cvpr}      %

\ifdefined\pdfinclusioncopyfonts\pdfinclusioncopyfonts=1\fi

\usepackage{cuted} %

\usepackage{currfile} %

\usepackage{caption} %


\usepackage{multirow}
\usepackage{makecell}
\usepackage{tabularx}
\usepackage{array}
\usepackage{colortbl}
\usepackage{pifont}     %
\usepackage[inline]{enumitem}

\newcommand{\bench}{SniffQA\xspace}
\newcommand{\model}{SniffTrace\xspace}

\newcommand{\vis}{SniffQA-C\xspace}

\newcommand{\modReader}{belief reader\xspace}

\newcommand{\modBulb}{Odor Belief Field\xspace}
\newcommand{\modCOR}{Cortical Olfactory Reasoning\xspace}
\newcommand{\modRegime}{familiarity gate\xspace}

\newcommand{\modContext}{associative context\xspace}   %

\newcommand{\kb}{OdorKB\xspace}
\newcommand{\cmark}{\ding{51}}
\newcommand{\xmark}{\ding{55}}

\newcommand{\na}{}  %
\definecolor{abG}{HTML}{D6EBEF}\definecolor{abGd}{HTML}{12657A}
\definecolor{abC}{HTML}{F4DCE4}\definecolor{abCd}{HTML}{981545}
\definecolor{abB}{HTML}{DEDFF2}\definecolor{abBd}{HTML}{1E2370}
\definecolor{abK}{HTML}{F1E3D3}\definecolor{abKd}{HTML}{8C5218}
\definecolor{abE}{HTML}{DDEBDA}\definecolor{abEd}{HTML}{2F6B2A}
\definecolor{grp}{HTML}{E6E6E6}
\definecolor{oursc}{HTML}{E6F5FF}\definecolor{upc}{HTML}{1E7B34}\definecolor{downc}{HTML}{C0262D}

\colorlet{bestc}{black!28}\colorlet{secondc}{black!10}

\usepackage[most]{tcolorbox}
\definecolor{boxblue}{HTML}{3F72B5}\definecolor{boxgrey}{HTML}{5B6472}
\newtcolorbox{promptbox}[1]{enhanced, colback=boxblue!4, colframe=boxblue!70, colbacktitle=boxblue!16, coltitle=black,
  title={#1}, fonttitle=\bfseries\footnotesize, fontupper=\footnotesize, boxrule=0.5pt, arc=2pt, left=4pt, right=4pt, top=3pt, bottom=3pt,
  before skip=6pt, after skip=6pt}
\newtcolorbox{qabox}[2]{enhanced, colback=white, colframe=#1d!75, colbacktitle=#1, coltitle=black,
  title={#2}, fonttitle=\bfseries\footnotesize, fontupper=\footnotesize, boxrule=0.6pt, arc=2pt, left=4pt, right=4pt, top=3pt, bottom=3pt,
  before skip=5pt, after skip=5pt}   %

\definecolor{cvprblue}{rgb}{0.21,0.49,0.74}
\usepackage[pagebackref,breaklinks,colorlinks,allcolors=cvprblue]{hyperref}

\def\confName{CVPR}
\def\confYear{2027}

\title{\texorpdfstring{\raisebox{-0.27\height}{\includegraphics[height=1.3em]{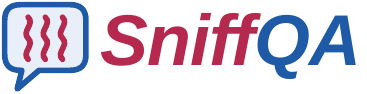}}}{SniffQA}: Smelling and Reasoning about Hidden Sources in Odor Mixtures}

\author{
Like Liu \quad Shriram Damodaran \quad Soumyaratna Debnath \quad Jiayi Sun \quad Lin Wang$^{*}$\\[3pt]
EmPACT Lab, Nanyang Technological University, Singapore
}

\makeatletter
\patchcmd{\@maketitle}{\vskip .375in}{\vskip .1in}{}{\PackageError{arxiv}{title patch 1 failed}{}}
\patchcmd{\@maketitle}{\vspace*{24pt}}{\vspace*{10pt}}{}{\PackageError{arxiv}{title patch 2 failed}{}}
\patchcmd{\@maketitle}{\vspace*{12pt}}{\vspace*{6pt}}{}{\PackageError{arxiv}{title patch 3 failed}{}}
\makeatother
\AtBeginDocument{\AddToShipoutPicture*{\AtPageUpperLeft{\put(\LenToUnit{0.8125in},\LenToUnit{-0.84in}){%
  \includegraphics[height=0.40in]{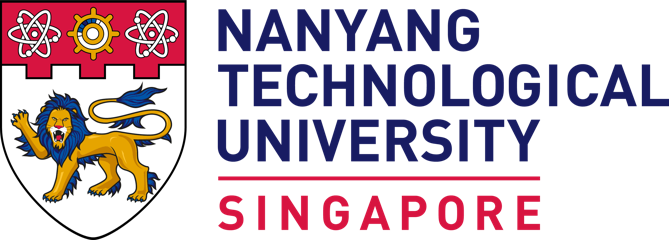}\hspace{14pt}\includegraphics[height=0.40in]{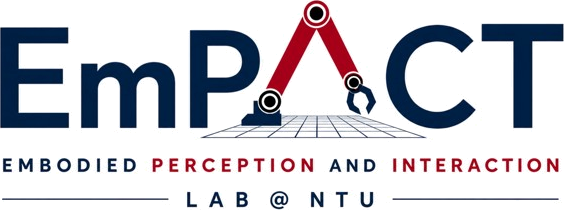}}}}}


\begin{document}
\maketitle
\begingroup\renewcommand{\thefootnote}{}\footnotetext{$^{*}$Corresponding author: linwang@ntu.edu.sg}\endgroup

\begin{strip}
\centering
\vspace{-40pt}
\includegraphics[width=\linewidth]{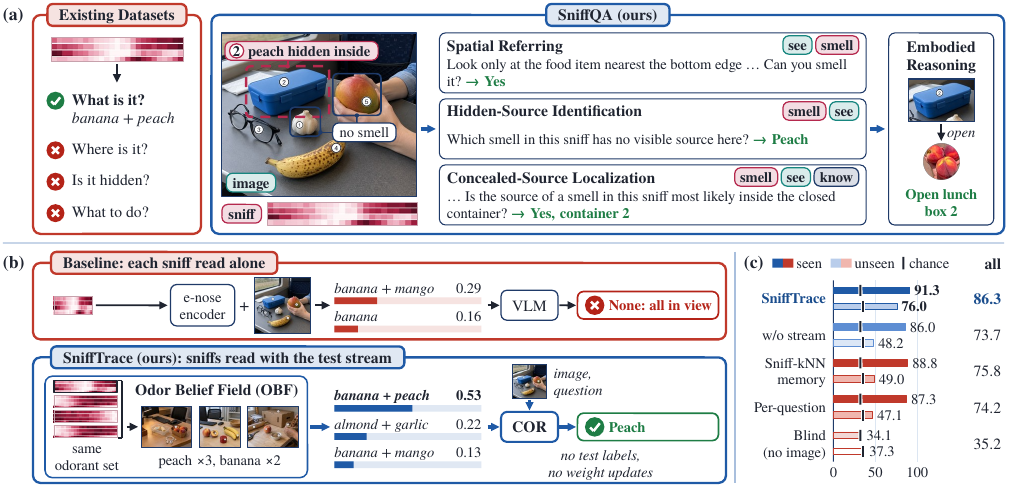}
\captionsetup{hypcap=false}
\vspace{-20pt}
\captionof{figure}{\textbf{Smell tells an agent about sources it cannot see.}
(\textbf{a})~Existing olfaction datasets ask only what a sniff contains. In contrast, \textbf{\bench} is the first dataset to ask where its smells come from, including hidden sources, up to embodied reasoning about the next step. The \emph{see}, \emph{smell}, and \emph{know} tags mark the evidence each question needs.
(\textbf{b})~Our adapted baseline reads this sniff alone as banana + mango, and answers that every source is in view.
In contrast, \textbf{\model} pools the test sniffs of the same odorant set into an \emph{\modBulb} (OBF), and \emph{\modCOR} (COR) answers from this belief: the peach.
(\textbf{c})~With Qwen3.5-4B as the reasoning backbone, \model reaches 86.3\% overall and 76.0\% on unseen mixtures, above the variant without the test stream (w/o stream) and all baselines.}
\captionsetup{hypcap=true}
\label{fig:teaser}%
\vspace{-8pt}
\end{strip}

\begin{abstract}
\par\vspace{-12pt}\noindent
Smell often reveals what sight misses, such as fruit sealed in a bag, and electronic noses (e-noses) now let machines record odors.
However, olfactory reasoning lacks benchmarks: existing olfaction datasets focus on odor classification or retrieval, and multimodal benchmarks omit olfaction.
To this end, we introduce \textbf{\bench}, to our knowledge the first benchmark for vision--olfaction--language (VOL) question answering, with \textbf{30K} questions across 16 tasks on 4,596 images, each assigned real e-nose recordings of \textbf{111} food-odor mixtures.
We fix the smell of each image before writing its questions, which controls which sources are hidden and makes both vision and olfaction necessary.
We further provide challenging evaluation settings, including held-out mixtures and a corruption set (\eg, darkness, haze, and occlusion), with human review and refinement.
Based on \bench, we propose a novel bio-inspired approach, \textbf{\model}, for the perception bottleneck: existing e-nose encoders identify the exact odorants of fewer than 7\% of sniffs from unseen mixtures.
It builds on a key observation: the odorants of an ambiguous sniff can be inferred from the other sniffs of its food batch.
\textbf{Odor Belief Field (OBF)} first pools unlabeled sniffs that share an odorant set with a hierarchical Dirichlet model and identifies each group from its images; a familiarity gate separates known from new batches, and an associative context captures cross-batch relations.
\textbf{Cortical Olfactory Reasoning (COR)} then answers from the odor belief, its uncertainty, and the image.
Extensive experiments show that \model achieves \textbf{86.3\%} accuracy with Qwen3.5-4B, \textbf{12.1} points above the best per-question model, and \textbf{76.0\%} on unseen mixtures, \textbf{15.2} points above the strongest baseline.
Project page: \url{https://empactlab.github.io/SniffQA/}.
\end{abstract}

\vspace{-16pt}
\section{Introduction}
\label{sec:intro}
\vspace{-3pt}

Humans rely on smell to perceive what they cannot see.
A sweet note on entering a kitchen suggests fruit before any fruit is in view.
People are poor at identifying the components of a smell mixture~\cite{laing1989mixtures}, yet sight shapes what they smell~\cite{morrot2001color,gottfried2003nose}, and smell helps them find a source when vision fails~\cite{rekow2022smell,raithel2021nose}.
Electronic noses (e-noses), arrays of gas sensors, now let machines record such smells, including everyday foods and their mixtures~\cite{feng2025smellnet}.
Consider \cref{fig:teaser}.
The air carries banana and peach, but no peach is in view, and the mango and garlic in view give off no smell.
To tell which item smells, that the peach is hidden, which container holds it, and where to search, an agent must combine smell, sight, and knowledge.
However, \textit{reasoning with smell still lacks a benchmark}.
Smells have been paired with images~\cite{ozguroglu2025nysmells,kim2026seesniff} and language~\cite{tsonis2026scent,zhou2025strangesmell}, but these datasets ask what a smell is, not where it comes from, and none scores questions about sources out of view (\cref{tab:hand_compare}).
Multimodal benchmarks cover images~\cite{liu2024mmbench}, audio~\cite{chen2024voicebench,li2025omnibench}, and touch~\cite{fu2024tvl}, but not smell.
Even robots that localize gas sources with visual semantics~\cite{monroy2018semantic} have no benchmark for this kind of reasoning~\cite{france2025position}.
 
\begin{figure*}[t]
  \centering
  \includegraphics[width=\linewidth]{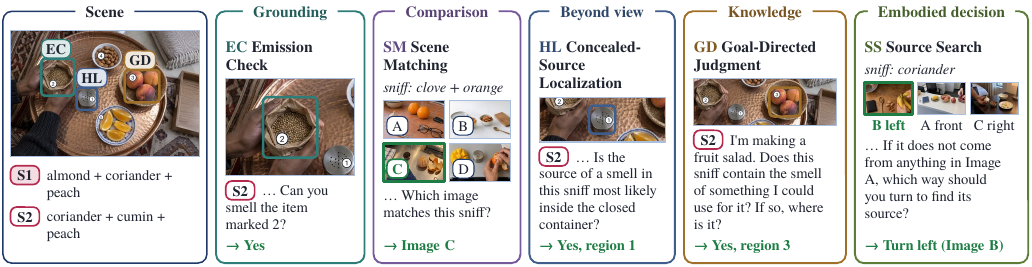}
  \vspace{-20pt}
  \caption{\textbf{Representative tasks of \bench, one per ability.}
S1 and S2 are the sniffs of the two scene smells assigned to the scene on the left; EC, HL and GD ask about this scene with S2, and SM and SS use other test images.
Questions are quoted from the test split (``\dots'': omission), keys in green; all 16 tasks are in \cref{fig:supp_demo_all}, complete examples in \cref{sec:supp-examples}.}
  \label{fig:demo}
  \vspace{-9pt}
\end{figure*}

\noindent \textbf{\underline{Our Contributions}}. To this end, we introduce \textbf{\bench}, to our knowledge \textbf{the first benchmark for vision--olfaction--language (VOL) question answering}, in which a model answers questions about a scene from its image and real e-nose recordings (\cref{sec:benchmark}).
It contains 30$K$ multiple-choice questions in 16 tasks that span five abilities (\cref{fig:demo}), posed on 4,596 generated and real images.
The e-nose recordings cover 111 food-odor mixtures of up to three of 12 odorants, but they are not recorded at the pictured scenes.
Instead, we assign each image a \emph{scene smell}, one or two recorded mixtures that stand for what its air contains, and state this convention to every model (\cref{sec:task}).
Because the scene smell of each image is fixed before its questions are written, \bench \textit{controls which sources are hidden and makes both vision and olfaction necessary}~\cite{goyal2017vqa2,chen2024mmstar,hudson2019gqa}: fine-tuned models without the smell, the image, or both stay near chance (34.6--35.2\% against 33.3\%; \cref{tab:supp_blind}).
We further provide held-out mixtures and the corruption suite \vis (darkness, haze, and occlusion), with human review and refinement.
 
Based on \bench, we propose a novel bio-inspired approach, \textbf{\model}, for the \textbf{perception bottleneck}.
Given the true odorant sets, a fine-tuned reader achieves 98.5\% accuracy and zero-shot Qwen models achieve 63.8--72.8\% (\cref{sec:main}).
The difficulty therefore lies mainly in perceiving the smell.
Perception runs through the e-nose encoder, the network that maps the gas-sensor signal of a sniff to the odorants it contains, and existing encoders read one recording at a time~\cite{feng2025smellnet,kim2026seesniff,stefanone2025transformer}.
SmellNet~\cite{feng2025smellnet} records each mixture across collection periods with different food samples, termed \emph{food batches}.
Between batches, the signal of the same odorant set shifts by 3.2 times its distance to the nearest other set (\cref{fig:analysis}a).
As a result, every single-sniff encoder we trained identifies the exact odorants of fewer than 7\% of sniffs from unseen mixtures (\cref{tab:perception}).
 
Within one food batch, however, the nearest sniff from another recording shares its odorants in 70--100\% of cases.
Pooled over the sniffs of one odorant set, the foods in view identify that set in 87\% of cases.
\model builds on this key observation: \textbf{the odorants of an ambiguous sniff can be inferred from the other sniffs of its food batch}.
It infers what is specific to each food batch from the unlabeled test stream and learns what transfers across batches, without test labels, session tags, or weight updates.

Inspired by the olfactory pathway~\cite{mombaerts1996map,wilson2011odorobjects}, \model separates perception from reasoning.
We first propose \textbf{\modBulb} (\textbf{OBF}), a posterior over odorant sets for every sniff (\cref{sec:encoding}).
In particular, a hierarchical Dirichlet model~\cite{teh2006hdp} pools unlabeled sniffs that share an odorant set and identifies each group from its images.
A familiarity gate separates food batches met in training from new ones, and an associative context adds relations shared across batches. We then propose \textbf{\modCOR} (\textbf{COR}) that reads the odor belief and its uncertainty as text, together with the image and the question, and gives the answer (\cref{sec:reasoning}).
 
Extensive experiments show that \model, with Qwen3.5-4B, answers \textbf{86.3\%} of the questions (\cref{tab:gen_main}).
This is 12.1 points above the best per-question e-nose model and 10.5 points above Sniff-kNN memory, which reads the same stream with the encoder alone.
On unseen mixtures, \model answers \textbf{76.0\%}, whereas the strongest baseline reaches 60.7\%.
Beyond the benchmark, these results suggest that a robot collecting many sniffs in one environment may not need the labeled transfer samples on which e-nose drift correction relies~\cite{vergara2012drift,zhang2014daelm}.

\section{Related Work}
\label{sec:related}
 
\begin{table*}[t]
  \centering
  \footnotesize \setlength{\tabcolsep}{3.1pt}
  \renewcommand{\cmark}{\textcolor{upc}{\ding{51}}}
  \renewcommand{\xmark}{\textcolor{downc}{\ding{55}}}
  \newcommand{\pmark}{\textcolor[HTML]{B7791F}{$\boldsymbol{\sim}$}}
  \definecolor{oursrow}{HTML}{E6F5FF}
  \caption{\textbf{Comparison with existing olfaction datasets.} \cmark: yes; \pmark: partly; \xmark: no; --: not applicable or not reported. $^\dagger$Number of sniff--image pairs in its training split. $^\ddagger$Questions without reference answers.}
  \label{tab:hand_compare}
  \vspace{-8pt}
  \begin{tabular}{@{}l ccccc cc rr l@{}}
    \toprule
    & \multicolumn{5}{c}{\textbf{Data}} & \multicolumn{2}{c}{\textbf{Evaluation}} & \multicolumn{2}{c}{\textbf{Scale}} & \\
    \cmidrule(lr){2-6} \cmidrule(lr){7-8} \cmidrule(lr){9-10}
    \textbf{Dataset} & \makecell{\textbf{Pure}\\\textbf{odors}} & \makecell{\textbf{Mixed}\\\textbf{odors}} & \textbf{Images} & \textbf{Language} & \textbf{QA} & \makecell{\textbf{Hidden}\\\textbf{sources}} & \makecell{\textbf{Shortcut}\\\textbf{control}} & \textbf{\#Images} & \textbf{\#Questions} & \textbf{Task} \\
    \midrule
    SmellNet~\cite{feng2025smellnet} & \cmark & \cmark & \xmark & \xmark & \xmark & -- & \xmark & -- & -- & odor classification \\
    New York Smells~\cite{ozguroglu2025nysmells} & \cmark & \xmark & \cmark & \xmark & \xmark & \xmark & \xmark & 7,000 & -- & smell-to-image matching \\
    See \& Sniff~\cite{kim2026seesniff} & \cmark & \xmark & \cmark & \xmark & \xmark & \xmark & \pmark & 5,411$^\dagger$ & -- & smell source segmentation \\
    SCENT~\cite{tsonis2026scent} & \cmark & \xmark & \cmark & \cmark & \xmark & \pmark & \xmark & 6,932 & -- & smell-to-image / text matching \\
    COLIP-2~\cite{france2026colip2} & \cmark & \xmark & \cmark & \pmark & \xmark & \xmark & \xmark & -- & -- & smell-to-image / text matching \\
    CIAO~\cite{zhou2025strangesmell} & \cmark & \xmark & \xmark & \cmark & \pmark & -- & \xmark & -- & 32,631$^\ddagger$ & dialogue with e-nose tools \\
    \midrule
    \rowcolor{oursrow} \textbf{\bench (ours)} & \cmark & \cmark & \cmark & \cmark & \cmark & \cmark & \cmark & \textbf{4,596} & \textbf{30,000} & \textbf{reasoning QA} \\
    \bottomrule
  \end{tabular}
   \vspace{-10pt}
\end{table*}

\noindent \textbf{Multimodal reasoning.}
Visual question answering tests how models relate the objects in a scene.
CLEVR~\cite{johnson2017clevr} generates questions as programs over controlled scenes to isolate compositional reasoning, and GQA~\cite{hudson2019gqa} extends such programs to natural images through scene graphs.
Later benchmarks verify that the answers depend on the image, using complementary image pairs against language priors~\cite{goyal2017vqa2} and tests for questions that can be answered without the image~\cite{liu2024mmbench,chen2024mmstar}.
Benchmarks for other senses cover visual--acoustic reasoning~\cite{gong2024avodyssey,li2025omnibench}, cross-modal hallucination~\cite{sungbin2025avhbench}, and touch~\cite{fu2024tvl,yu2024octopi}, but none includes e-nose measurements.
\bench \textbf{\textit{brings these evaluation principles to olfaction}}: its questions are generated from programs over scene graphs and odor compositions, and its answers are balanced against single-modality cues (\cref{sec:generation}).
 
\noindent \textbf{Machine olfaction.}
Existing datasets mainly evaluate recognition and matching (\cref{tab:hand_compare}).
SmellNet~\cite{feng2025smellnet} records single odors and their mixtures with an e-nose for classification and composition prediction, but has no images.
New York Smells~\cite{ozguroglu2025nysmells} pairs smells with images of objects in the wild, See \& Sniff~\cite{kim2026seesniff} pairs SmellNet sniffs with web images to segment the smelled ingredient, and COLIP-2~\cite{france2026colip2} aligns molecules, sensor signals, images, and odor descriptors.
SCENT~\cite{tsonis2026scent} comes closest to reasoning about sources, separating object from environmental odors with scene descriptions, and CIAO~\cite{zhou2025strangesmell,zhou2025llmsmell} gives conversational access to e-nose tools, with questions that have no reference answers.
None of these datasets pairs images with odor mixtures, and none scores questions about sources out of view.
\textbf{\textit{\bench is the first to combine real odor-mixture recordings with images and language}}, \textbf{\textit{scored questions with reference answers}}, \textbf{\textit{hidden sources}}, and \textbf{\textit{control of single-modality shortcuts}}, over 16 tasks and 30$K$ questions.
 
\noindent \textbf{Contextual inference.}
E-nose signals drift across measurement conditions and food batches.
Drift compensation with classifier ensembles~\cite{vergara2012drift} or domain adaptation~\cite{zhang2014daelm} relies on labeled samples from the drifted conditions.
Unsupervised drift adaptation~\cite{zhang2025amds} and test-time adaptation such as T3A~\cite{iwasawa2021t3a} and RoTTA~\cite{yuan2023rotta} learn from unlabeled data, but only for classes seen in training.
Transductive few-shot inference~\cite{boudiaf2020tim}, neural processes~\cite{garnelo2018cnp}, and hierarchical Dirichlet processes~\cite{teh2006hdp} instead exploit relations among observations, and few-shot transduction requires labeled examples of the new classes.
A new food batch offers neither labels nor a fixed label set, only unlabeled sniffs and their images.
\model therefore \textbf{\textit{infers the belief of each sniff jointly with the other sniffs of its food batch}}, identifying each group from its images in an \modBulb, and reasons from that belief (\cref{sec:method}).
 
\begin{figure}[t]
  \centering
  \includegraphics[width=\linewidth]{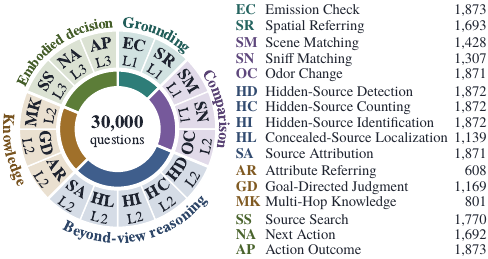}
  \caption{\textbf{The 16 tasks of \bench in five abilities}, each with its level of inference (L1 in view, L2 beyond view, L3 action) and its number of scored questions over all splits (24,711; 30K with the L0 diagnostics of \cref{fig:supp_l0}; definitions in \cref{tab:supp_tasks}).}
  \label{fig:overview}
  \vspace{-10pt}
\end{figure}

\vspace{-8pt}
\section{The \bench Dataset}
\vspace{-3pt}
\label{sec:benchmark}
\label{sec:task}
\label{sec:tasks}

\noindent\textbf{Questions and tasks.}
Each question in \bench pairs an image, whose food groups, closed containers, and some odorless items carry numbered marks~\cite{yang2023som}, with one or more sniffs and a multiple-choice question of two to four options, one of which is the \emph{key}.
An \emph{odorant} is one of the twelve food odor categories in \bench.
A \emph{mixture} contains one to three SmellNet odorants, and its \emph{odorant set} specifies their identities without ratios.
A \emph{scene smell} is a mixture assigned to an image (one or two per image).
A \emph{sniff} is a 25\,s window of an e-nose recording of a scene smell, providing the sensor input in the e-nose protocol.
The system prompt states the following conventions: visible foods may emit no detectable odor, and odors may originate from sources out of view (\cref{sec:supp-prompt,sec:supp-wording}); sniffs provide no directional information.
The 16 scored tasks span five abilities (\cref{fig:demo,fig:overview}, \cref{sec:supp-tasks}; complete examples in \cref{sec:supp-examples}): \emph{grounding} odors to visible sources, \emph{comparison} of scenes, sniffs, and their changes, \emph{beyond-view reasoning} about hidden and enclosed sources, \emph{knowledge} of odor-related facts beyond the sensor signal, and \emph{embodied decision} on where to search and how actions affect the scene. Five perception diagnostics (L0) are reported separately (\cref{fig:supp_l0}, \cref{tab:supp_l0}).

\vspace{3pt}
\label{sec:data}
\noindent\textbf{Smells, images, and knowledge.}
The sniffs are real SmellNet~\cite{feng2025smellnet} recordings of 111 mixtures of the twelve odorants that can appear in a scene, split into \emph{seen} mixtures, which also occur in training, and \emph{unseen} ones, with no recording shared across splits (\cref{sec:supp-smell}).
Half of the questions in each split use \emph{generated scenes}, rendered by GPT Image~2.5~\cite{gptimage25} from scene graphs across 15 everyday contexts, with no overlap in scene locations across splits. The other half use \emph{real photographs} containing foods from the twelve odorant categories, some edited to add food items or closed containers (\cref{sec:supp-gen,sec:supp-real,sec:supp-edits}, \cref{fig:supp_examples}).
SAM~3~\cite{sam3} proposes and Qwen3.8-27B~\cite{qwen38} verifies every marked food group and container (\cref{sec:supp-ground}).
Our knowledge base, \kb, lists the sourced chemical families, everyday facets, and culinary uses of each odorant, with every answer-deciding entry reviewed (\cref{sec:supp-kb}, \cref{tab:supp_kb}).

\begin{figure}[t]
  \centering
  \includegraphics[width=\columnwidth]{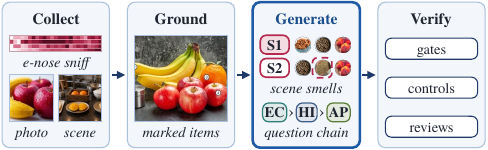}
  \vspace{-15pt}
  \caption{\textbf{Construction of \bench.}
  \ding{172}~Real e-nose recordings of mixtures of 12 food odorants are paired with web photos and generated scenes.
  \ding{173}~Every food and container is grounded and verified.
  \ding{174}~Each image first receives its scene smells (S1, S2; dashed: hidden sources), and 16 task programs then write a chain of questions.
  \ding{175}~Gates, sensory-ablation controls, and reviews check the result (\cref{sec:data,sec:generation,sec:quality}; details in \cref{fig:supp_pipeline}).}
  \label{fig:pipeline}
  \vspace{-10pt}
\end{figure}

\vspace{3pt}
\label{sec:generation}
\noindent\textbf{Scene-smell design and balancing.}
\bench \textbf{fixes the scene smells of each image before any question is written} (\cref{fig:pipeline}): one or two mixtures, each of $k$ odorants of which $h$ have no source in view.
A \emph{chain} of task programs over the scene graph, the scene smells, and \kb then returns the options, key, and rationale of each question (\cref{sec:supp-qa}).
This makes \textbf{hidden sources a controlled variable} and lets us \textbf{balance the answers against any single modality}.
Each odorant is out of view in 43--68\% of its test scene smells, so a smell alone barely reveals whether its source is visible.
Each food offered as an answer is correct about equally often, so the image alone does not pick the key, and every $h$ occurs for each $k$ (\cref{fig:supp_stats}, \cref{sec:supp-chains,sec:supp-balance}).
Two training-free gates check each build (\cref{sec:supp-gates}): the majority answer under single-modality cues stays within 10 points of chance in 88 of 96 task, image-source, and modality cells, and the prior over answer regions stays near guessing.

\vspace{3pt}
\label{sec:quality}
\noindent\textbf{Quality control.}
Claude Opus~5.5 checked every test image (16 checks) and question against its image, sniffs, and \kb, catching 93\% of planted wrong keys (\cref{sec:supp-ai}).
Four authors then reviewed a stratified 20\% of the test images and 10\% of the test questions and fixed the 31 problems confirmed among their flags (\cref{sec:supp-review}, \cref{tab:supp_review}, \cref{fig:supp_workbench}).
Three \emph{sensory-ablation controls}, fine-tuned models that see only the text (\emph{Text-only}), lack the smell (\emph{Anosmic}), or lack the image (\emph{Blind}), score 34.6\%, 34.7\%, and 35.2\% (chance 33.3\%) and stay within 8 points of chance on every task except HI, whose key needs both smell and sight (\cref{tab:supp_blind}).

\vspace{3pt}
\label{sec:stats}
\noindent\textbf{Protocols and \vis.}
In the \emph{oracle-nose} protocol, a model reads the true composition of each sniff as text and answers zero-shot; in the \emph{e-nose} protocol, it reads the sensor recordings after training and answers each test question alone or \emph{streaming}.
When streaming, the 10,000 test questions (14,044 distinct sniffs, 460 recordings) form one unlabeled stream in a fixed order, and a question may use the images and sniffs of others but no labels, session tags, or questions on its own image or recording.
Balancing acts within a question; across questions, evidence is shared: pooled over the sniffs of one odorant set, the foods in view identify the set in 87\% of cases, which a streaming model may use (\cref{sec:method}).
The splits hold 17,000, 3,000, and 10,000 questions for training, validation, and test (\cref{sec:supp-comp}, \cref{tab:stats}, \cref{fig:supp_dataset}), and the main score is the accuracy over the 8,275 scored test questions.
\vis, a test-only suite in the style of ImageNet-C~\cite{hendrycks2019corruptions}, asks the single-image questions of 103 test images again on 5,106 \emph{corrupted twins} (darkness, haze, or a foreground occluder, three levels each) with the same sniffs and keys (\cref{sec:supp-vis}, \cref{tab:supp_hand_calib}).

\begin{figure*}[t!]
  \centering
  \includegraphics[width=\linewidth]{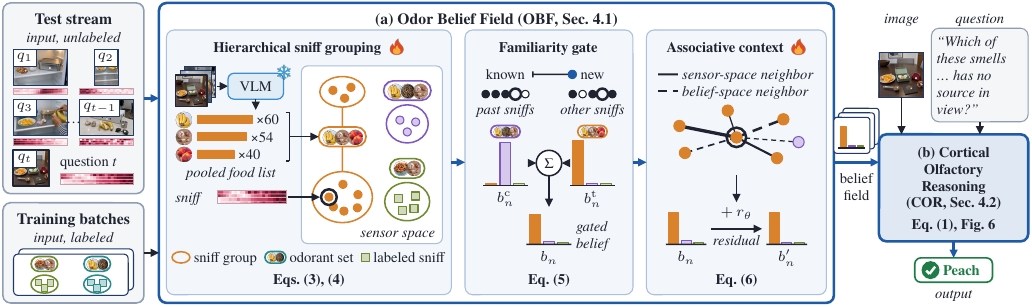}
  \vspace{-20pt}
  \caption{\textbf{An overview of \model.}
  Our framework consists of two modules: (a) the \modBulb (OBF, \cref{sec:encoding}), which infers the belief of each sniff in three steps, \ding{172}~hierarchical sniff grouping, \ding{173}~the familiarity gate and \ding{174}~the associative context; and (b) \modCOR (COR, \cref{sec:reasoning}), which answers from the belief, the image and the question (detailed in \cref{fig:reasoning}).
  Flames and snowflakes mark trained and frozen parts; bars: the beliefs of the sniff of question~$t$ (black ring); filled dots: the sniffs that a belief uses. Example: the scene smell of question~$t$ is banana + garlic + peach, and only the banana is in view.}
   \vspace{-10pt}
  \label{fig:method}
\end{figure*}

\vspace{-8pt}
\section{The \model Framework}
\vspace{-3pt}
\label{sec:method}
\setlength{\abovedisplayskip}{4pt}\setlength{\belowdisplayskip}{4pt}

\noindent\textbf{Problem formulation.}
A question in \bench provides an image $I_t$, a question $q_t$, and sniffs $x_t = (x_{t,1}, \dots, x_{t,n})$, each emitted by an unknown odorant set $S_{t,j} \in \mathcal{S}$ of at most three of the twelve odorants ($|\mathcal{S}| = 298$).
If the answer depends on the sniffs only through their odorant sets, the posterior predictive of the answer factorizes as
\begin{equation}
\small
p(a | q_t, I_t, x_t, \mathcal{H}, \mathcal{D}) = \textstyle\sum_{S_t} p(a | S_t, q_t, I_t)\, p(S_t | x_t, I_t, \mathcal{H}, \mathcal{D}),
\label{eq:factor}
\end{equation}
where $\mathcal{D}$ is the labeled training data and $\mathcal{H}$ the unlabeled stream of test questions.
The first factor is the \emph{reasoning} term, and the second the \emph{perception} term, which we call the \emph{belief}.
The belief is where the difficulty lies: given the true odorant sets, a reader answers 98.5\% of the questions (\cref{sec:main}).

\noindent\textbf{Overview.}
Following the biological olfactory pathway, which first organizes incoming signals and then interprets them~\cite{mombaerts1996map,wilson2011odorobjects}, \model has two modules (\cref{fig:method}).
The \emph{\modBulb} (OBF, \cref{sec:encoding}) estimates the perception term by inferring the belief of each sniff jointly with its food batch, and \emph{\modCOR} (COR, \cref{sec:reasoning}) estimates the reasoning term from the belief, the image, and the question.

\subsection{Odor Belief Field (OBF)}
\label{sec:encoding}
\label{sec:identify}

One sniff does not determine its odorants because the sensor signature shifts between food batches (\cref{fig:analysis}a).
Within a batch, however, the \emph{sensor} tells which sniffs share a set, the \emph{images} identify a set (\cref{sec:intro}), and only 3--26 of the 298 sets occur.
The OBF exploits these properties under one principle, \textbf{infer what is specific to a batch and learn what transfers between batches}, in the three steps of \cref{fig:method}.

\noindent\textbf{\ding{172}~Hierarchical sniff grouping.}
We use a hierarchical Dirichlet process (HDP)~\cite{teh2006hdp} to group sniffs and infer their odorant sets, allowing each batch to have an unknown number of active sets while sharing statistical information across batches.
In Chinese-restaurant-franchise terms, each sniff group in \cref{fig:method} is a \emph{table}, its odorant set is the \emph{dish}, and each batch is a restaurant whose \emph{inventory} $G_b$ is drawn from a global distribution:
\begin{equation}
\small
\begin{aligned}
&G_0 \sim \mathrm{DP}(\beta, H),\; G_b \sim \mathrm{DP}(\alpha, G_0),\; S_A \sim G_b,\; A_n \sim \mathrm{CRP},\\
&x_n \sim p_{\text{sens}}(\cdot \mid A_n),\; V_n \sim p_{\text{vis}}(\cdot \mid S_{A_n}),
\end{aligned}
\label{eq:model}
\end{equation}
where $A_n$ is the table of sniff $n$, $x_n$ its sensor reading, and $V_n$ the food list that a frozen VLM gives for its image.
We add the labeled sniffs of the training batches as restaurants with observed dishes; $G_0$ keeps mass on sets never recorded.

\noindent\textit{Likelihoods.}
The visual likelihood treats the food list as a noisy-OR report of the set, and gives a table $A$ the evidence
$E_A(S) = \sum_{n \in A} \big[\log P(V_n \mid S) - \log P(V_n)\big]$.
It uses the images alone and treats the option images of a question as exchangeable, so it cannot reveal the key.
The sensor likelihood is $\phi(d_{AB}/\sigma)$, the log odds that two tables $A$ and $B$ share a set given their distance $d_{AB}$ in units of the local sensor noise $\sigma$.
Both likelihoods are fitted once on the training batches (\cref{sec:supp-impl}).

\noindent\textit{Inference.}
Inference is approximate and has two stages, grouping and identification, as the sensor depends only on the table and the image only on the dish.
For grouping, we merge tables greedily while the posterior odds favor a shared set:
\begin{equation}
\log O(A,B) = \phi\big(d_{AB}/\sigma\big) + \log \tfrac{Z(A \cup B)}{Z(A)\,Z(B)},
\label{eq:merge}
\end{equation}
where $Z(A) = \sum_S G_0(S)\, e^{E_A(S)}$ is the marginal likelihood of the images of a table under one dish; the sensor term \textbf{proposes a merge, and the visual term confirms it}.
For identification, we refine the tables with soft memberships and assign each table its dish under the inventory:
\begin{equation}
q_A(S) \propto \big(C_{-A}(S) + \alpha\, G_0(S)\big)\, \exp E_A(S),
\label{eq:dish}
\end{equation}
where $C_{-A}(S)$ counts the other tables that serve $S$.
The prior favors the few sets in use, and the pooled images choose among them.
Since the test stream carries no batch tags, its tables share one inventory, to which a labeled table contributes in proportion to the probability that its batch is present.
The belief of a sniff is then a mixture of the dishes of its candidate tables, $\tilde b_n(S) = \sum_{A} r_{nA}\, q_A(S)$, where $r_{nA}$ is the soft membership of sniff $n$ in table $A$, computed with its own recording and image held out.

\noindent\textbf{\ding{173}~Familiarity gate.}
The test stream mixes batches met in training, which can be \emph{recognized}, with new ones, which must be \emph{learned} from their own unlabeled sniffs.
For recognition, a sensor classifier trained on the labeled sniffs identifies 65\% of the sniffs of a known batch, and we add its log-likelihood ratio to the belief of a table, weighted by the probability that the table is known.
We compute two beliefs of the form $\tilde b_n$ (\cref{eq:merge,eq:dish}) for each sniff.
The \emph{causal} belief $b^{\mathrm{c}}_n$ is computed from the past sniffs of the stream, $\mathcal{H}_{<t}$, and is used for known batches.
The \emph{transductive} belief $b^{\mathrm{t}}_n$ is computed from the other sniffs of the stream with eight-fold cross-fitting, and is used for new batches.
The \emph{gated belief} is their weighted average, with the \emph{regime posterior} $p(\text{known} \mid x_n)$, the probability that sniff $n$ comes from a known batch, as the weight:
\begin{equation}
b_n(S) = p(\text{known} \mid x_n)\, b^{\mathrm{c}}_n(S) + p(\text{new} \mid x_n)\, b^{\mathrm{t}}_n(S).
\label{eq:gate}
\end{equation}
The regime posterior is computed from the nearest labeled-sniff distance and the classifier's gain over the prior in predicting table images, achieving an AUC of 0.91 for batch familiarity.

\begin{figure}[t!]
  \centering
  \includegraphics[width=\linewidth]{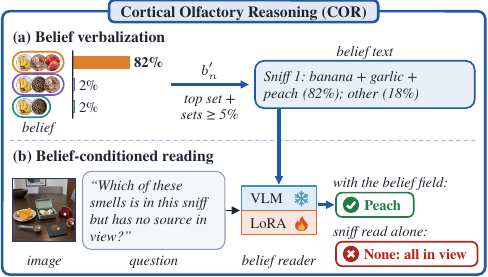}
  \caption{\textbf{Details of \modCOR.}
  (a)~The belief of a sniff is written as text. (b)~The \modReader answers from the image, the question and the belief text; with the sniff read alone it answers wrongly (prompts: \cref{sec:supp-prompt}).}
  \label{fig:reasoning}
  \vspace{-10pt}
\end{figure}

\noindent\textbf{\ding{174}~Associative context.}
Some relations lie outside \cref{eq:model} but hold in every batch: the sensor may split one set into several tables, a two-food set shares its foods with the corresponding single-food sets, and the belief of a sniff should agree with those of its nearest sniffs.
We learn these relations with a small attention network over the neighbors of a sniff, as a residual on \cref{eq:gate}.
For a sniff $n$ and each of the 16 leading sets $S$ of its belief,
\begin{equation}
\log b'_n(S) = \log b_n(S) + r_\theta\big(n, S \mid \mathcal{N}_n\big),
\label{eq:ctx}
\end{equation}
where $\mathcal{N}_n$ holds the neighbors of sniff $n$ in sensor space and in belief space, excluding its own recording and question.
The network $r_\theta$ attends over these neighbors to read their belief in $S$ and their mass on the supersets and subsets of $S$ (\cref{sec:supp-encoding}).
Its inputs carry no set identity, task, question text, or key image.
Its last layer is initialized to zero, and it is trained on simulated streams of the training batches, with each batch held out in turn.
The refined beliefs $b'_n$ of all sniffs form the \emph{belief field} that COR reads.

\subsection{Cortical Olfactory Reasoning (COR)}
\label{sec:reasoning}
\label{sec:reader}

COR estimates the reasoning term of \cref{eq:factor} from the belief field and the image, in two steps (\cref{fig:reasoning}).

\noindent\textbf{Belief verbalization.}
The belief $b'$ of each sniff is written as one line of text: its most probable odorant set and up to three more above 5\%, each with its calibrated probability, followed by the remaining mass as ``other'' (\cref{fig:reasoning}a; format in \cref{sec:supp-reader-impl}).
The text conveys the uncertainty under which the model must reason and keeps the interface interpretable: an error can be attributed to perception or to reasoning, and the same belief can serve any VLM.

\noindent\textbf{Belief-conditioned reading.}
A pretrained VLM, the \emph{\modReader}, receives the image, the question, and the belief text, and approximates the sum in \cref{eq:factor} in a single pass. 
It weighs the candidate sets against the items in view, so that a likely smell whose food is not in view points to a hidden source.
We fine-tune Qwen3.5-4B~\cite{qwen35} with LoRA~\cite{hu2022lora} on beliefs computed without access to the batch of each training question, so that it sees beliefs as uncertain as those at test time and learns how far to trust them.
A tenth of the training questions carry no belief text (\cref{sec:supp-reader-impl}).
\section{Experiments}
\label{sec:experiments}

\begin{table*}[t]
  \centering
  \scriptsize
  \setlength{\tabcolsep}{2.1pt}
  \renewcommand{\arraystretch}{1.05}
  \caption{\textbf{Comparison on the \bench test split} (accuracy, \%; 8,275 scored questions). \emph{Main}: all scored questions; \emph{Seen} / \emph{Unseen}: mixtures in / not in training; \emph{L0}: perception diagnostics, not in Main. $^\dagger$: built by us on our encoder. Blue rows: \model; \textbf{bold} / \underline{underlined}: best / second best within each e-nose block. Right: accuracy per ability.}
  \label{tab:gen_main}
  \begin{minipage}[c]{0.715\linewidth}\resizebox{\linewidth}{!}{%
  \begin{tabular}{@{}l r r r |r r |r r r |r r r r r |r r r |r r r | r@{}}
    \toprule
    & & & & \multicolumn{2}{c|}{\cellcolor{abG}\textcolor{abGd}{\textbf{Grounding}}} & \multicolumn{3}{c|}{\cellcolor{abC}\textcolor{abCd}{\textbf{Comparison}}} & \multicolumn{5}{c|}{\cellcolor{abB}\textcolor{abBd}{\textbf{Beyond view}}} & \multicolumn{3}{c|}{\cellcolor{abK}\textcolor{abKd}{\textbf{Knowledge}}} & \multicolumn{3}{c|}{\cellcolor{abE}\textcolor{abEd}{\textbf{Embodied}}} & \\
    \textbf{Setting} & \rotatebox{90}{\textbf{Main}} & \rotatebox{90}{Seen} & \rotatebox{90}{Unseen} & \rotatebox{90}{\shortstack[l]{Emission\\Check (\textbf{EC})}} & \rotatebox{90}{\shortstack[l]{Spatial\\Referring (\textbf{SR})}} & \rotatebox{90}{\shortstack[l]{Scene\\Matching (\textbf{SM})}} & \rotatebox{90}{\shortstack[l]{Sniff\\Matching (\textbf{SN})}} & \rotatebox{90}{\shortstack[l]{Odor\\Change (\textbf{OC})}} & \rotatebox{90}{\shortstack[l]{Hidden-Source\\Detection (\textbf{HD})}} & \rotatebox{90}{\shortstack[l]{Hidden-Source\\Counting (\textbf{HC})}} & \rotatebox{90}{\shortstack[l]{Hidden-Source\\Identification (\textbf{HI})}} & \rotatebox{90}{\shortstack[l]{Concealed-Source\\Localization (\textbf{HL})}} & \rotatebox{90}{\shortstack[l]{Source\\Attribution (\textbf{SA})}} & \rotatebox{90}{\shortstack[l]{Attribute\\Referring (\textbf{AR})}} & \rotatebox{90}{\shortstack[l]{Goal-Directed\\Judgment (\textbf{GD})}} & \rotatebox{90}{\shortstack[l]{Multi-Hop\\Knowledge (\textbf{MK})}} & \rotatebox{90}{\shortstack[l]{Source\\Search (\textbf{SS})}} & \rotatebox{90}{\shortstack[l]{Next\\Action (\textbf{NA})}} & \rotatebox{90}{\shortstack[l]{Action\\Outcome (\textbf{AP})}} & \rotatebox{90}{L0 (diagn.)} \\
    \midrule
    Chance & 33.3 & 32.2 & 35.5 & 50.0 & 50.0 & 25.0 & 25.0 & 33.3 & 50.0 & 25.0 & 25.0 & 40.4 & 33.3 & 25.0 & 25.0 & 25.0 & 33.3 & 27.0 & 25.0 & 38.3 \\
    \midrule
    \rowcolor{grp}\multicolumn{21}{@{}l@{}}{\,\textit{Oracle-nose protocol: zero-shot, true composition as text}} \\
    Qwen3.5-4B~\cite{qwen35} & 63.8 & 64.4 & 62.6 & 77.7 & 74.4 & 85.5 & 71.2 & 54.8 & 89.0 & 40.8 & 76.6 & 55.3 & 75.4 & 47.8 & 43.9 & 45.5 & 70.8 & 66.9 & 25.4 & 96.1 \\
    Qwen3.8-27B~\cite{qwen38} & 72.8 & 73.9 & 70.7 & 88.2 & 83.5 & 64.2 & 92.7 & 85.2 & 87.9 & 58.2 & 85.9 & 52.9 & 68.0 & 60.2 & 61.3 & 67.1 & 94.1 & 70.3 & 34.0 & 98.7 \\
    \midrule
    \rowcolor{grp}\multicolumn{21}{@{}l@{}}{\,\textit{E-nose protocol on Qwen3.5-4B, each question alone (cascades: the sniff as text)}} \\
    Sensor numbers & 34.5 & 33.7 & 36.4 & 48.8 & 50.3 & 24.3 & 25.7 & 33.1 & 50.2 & 23.3 & 33.6 & 41.2 & 33.1 & 31.7 & 28.2 & 31.6 & 33.5 & 31.1 & 24.5 & 46.4 \\
    SmellNet-LSTM~\cite{feng2025smellnet} & 72.2 & 83.3 & \textbf{49.2} & \underline{75.9} & 73.5 & \textbf{78.6} & \textbf{78.3} & 70.0 & \textbf{74.6} & \underline{57.9} & \underline{66.2} & \underline{77.7} & 60.5 & 77.4 & \underline{70.0} & \textbf{70.4} & 81.6 & 73.1 & \underline{77.7} & \textbf{76.6} \\
    SmellNet-Transformer~\cite{feng2025smellnet} & \underline{73.1} & \underline{86.1} & 45.9 & 75.3 & \underline{73.7} & \underline{75.3} & 75.0 & \underline{71.3} & \underline{73.3} & 54.9 & \textbf{67.4} & 77.5 & \underline{61.0} & \underline{82.8} & 67.8 & \underline{69.4} & \textbf{87.1} & \underline{86.6} & \textbf{78.2} & \underline{75.3} \\
    Our encoder$^\dagger$ & \textbf{74.2} & \textbf{87.3} & \underline{47.1} & \textbf{80.0} & \textbf{75.7} & 74.6 & \underline{77.6} & \textbf{72.1} & 71.8 & \textbf{59.5} & 63.9 & \textbf{79.6} & \textbf{63.6} & \textbf{84.4} & \textbf{75.4} & \underline{69.4} & \underline{86.5} & \textbf{86.7} & 75.8 & \textbf{76.6} \\
    \midrule
    \rowcolor{grp}\multicolumn{21}{@{}l@{}}{\,\textit{E-nose protocol on Qwen3.5-4B, streaming}} \\
    Sniff-kNN memory$^\dagger$ & 75.8 & 88.8 & 49.0 & 79.9 & 74.5 & 78.6 & 79.7 & 73.6 & 73.1 & 59.5 & 70.5 & 80.0 & 64.1 & 81.7 & 74.2 & 68.4 & \underline{92.2} & \underline{89.8} & 78.6 & 78.2 \\
    \quad + visual evidence$^\dagger$ & \underline{83.3} & \textbf{94.2} & \underline{60.7} & \underline{85.6} & \underline{83.6} & \textbf{88.3} & \underline{86.1} & \underline{80.5} & \underline{84.6} & \underline{67.4} & \underline{79.2} & \underline{87.2} & \underline{72.0} & \underline{87.1} & \underline{80.8} & \underline{75.7} & \textbf{95.7} & \textbf{95.4} & \underline{86.6} & \underline{81.2} \\
    \rowcolor{oursc}\textbf{\model} & \textbf{86.3} & \underline{91.3} & \textbf{76.0} & \textbf{89.7} & \textbf{88.2} & \underline{87.8} & \textbf{87.7} & \textbf{81.8} & \textbf{89.5} & \textbf{76.7} & \textbf{87.4} & \textbf{89.7} & \textbf{83.9} & \textbf{87.6} & \textbf{87.3} & \textbf{83.1} & 85.3 & 88.2 & \textbf{88.1} & \textbf{83.9} \\
    \midrule
    \rowcolor{grp}\multicolumn{21}{@{}l@{}}{\,\textit{\model on other backbones, streaming (w/o stream: \cref{tab:supp_pertask})}} \\
    \rowcolor{oursc}Qwen3.5-9B~\cite{qwen35} & 85.0 & 90.2 & 74.2 & 90.0 & 88.4 & 86.8 & 88.0 & 81.1 & 86.9 & 73.9 & 86.2 & 88.2 & 81.3 & 83.9 & 84.3 & 81.4 & 85.5 & 87.4 & 86.3 & 83.8 \\
    \rowcolor{oursc}Gemma-4-E4B~\cite{gemma4} & 79.9 & 88.3 & 62.5 & 85.6 & 83.8 & 82.4 & 86.6 & 73.6 & 84.4 & 61.8 & 77.5 & 85.5 & 78.7 & 82.3 & 79.8 & 81.1 & 81.0 & 80.0 & 80.2 & 77.3 \\
    \rowcolor{oursc}SmolVLM2-2.2B~\cite{smolvlm2} & 78.9 & 85.1 & 66.1 & 85.8 & 83.1 & 79.9 & 85.6 & 78.2 & 85.7 & 64.9 & 82.3 & 82.8 & 81.0 & 62.9 & 67.6 & 69.4 & 86.9 & 80.8 & 71.4 & 76.1 \\
    \bottomrule
  \end{tabular}}\end{minipage}\hfill
  \begin{minipage}[c]{0.272\linewidth}\centering\raisebox{-4.5pt}[\dimexpr\height-4.5pt\relax][0pt]{\includegraphics[width=\linewidth]{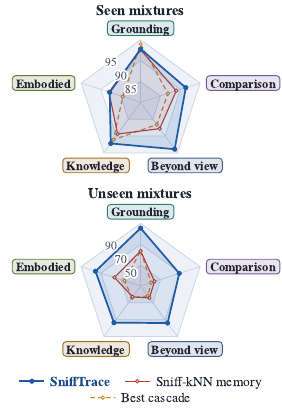}}\end{minipage}
  \vspace{-10pt}
\end{table*}

\begin{table}[t]
  \centering
  \footnotesize
  \setlength{\tabcolsep}{2.6pt}
  \caption{\textbf{Ablation study} (Qwen3.5-4B, \%). \emph{Answers}: accuracy on the test questions ($\Delta$ / $\Delta_{\text{U}}$: Main / Unseen against the full model); \emph{Belief}: test sniffs whose most probable set is the true one. By ability: \cref{tab:supp_ablation}.}
  \label{tab:gen_ablation}
  \begin{tabular}{@{}l rrr rr rr@{}}
    \toprule
    & \multicolumn{5}{c}{\textbf{Answers}} & \multicolumn{2}{c}{\textbf{Belief}} \\
    \cmidrule(lr){2-6}\cmidrule(l){7-8}
    \textbf{Variant} & \textbf{Main} & Seen & Uns. & $\Delta$ & $\Delta_{\text{U}}$ & All & Uns. \\
    \midrule
    \model & \textbf{86.3} & \textbf{91.3} & \textbf{76.0} &  &  & \textbf{63.5} & \textbf{38.4} \\
    \quad w/o \modContext & 83.6 & 89.7 & 70.9 & $-$2.7 & $-$5.1 & 59.9 & 32.2 \\
    \quad w/o batch inventory & 84.0 & 89.7 & 72.0 & $-$2.4 & $-$3.9 & 60.1 & 31.5 \\
    \quad w/o \modRegime & 81.9 & 89.1 & 67.0 & $-$4.4 & $-$9.0 & 58.1 & 28.6 \\
    \quad w/o labeled batches & 77.7 & 80.8 & 71.2 & $-$8.6 & $-$4.7 & 47.6 & 36.5 \\
    \quad w/o stream & 73.7 & 86.0 & 48.2 & $-$12.6 & $-$27.8 & 44.8 & 0.4 \\
    \midrule
    \quad 4 stream orders & 86.1 & 90.9 & 76.2 & $-$0.2 & +0.2 & & \\
    \quad 3 reader seeds & 86.5 & 91.4 & 76.3 & +0.2 & +0.4 & & \\
    \bottomrule
  \end{tabular}
  \vspace{-10pt}
\end{table}

\label{sec:setup}
\noindent\textbf{Implementation details.}
All trained models use 17,000 training questions spanning six food batches and are evaluated on the test split.
Every free quantity of the OBF is fitted on the training batches, by empirical Bayes or with one batch held out (\cref{sec:supp-impl}, \cref{tab:supp_hand_constants}; compute: \cref{sec:supp-compute}).
\model reads the 10,000 test questions as one unlabeled stream in a random order fixed in advance; a belief may use the sniffs and images of other questions, earlier or later.
Its reader is a LoRA adaptation of Qwen3.5-4B, Qwen3.5-9B~\cite{qwen35}, Gemma-4-E4B~\cite{gemma4}, or SmolVLM2~\cite{smolvlm2}, trained for two epochs, each backbone with its own food lists.
The variant \emph{w/o stream} answers each question alone from the classifier's posterior.
We report accuracy with 95\% bootstrap intervals over test images, paired for differences.

\noindent\textbf{Baselines.}
No published method answers VOL questions; we adapt published e-nose encoders and build baselines on our own encoder ($\dagger$ in \cref{tab:gen_main}).
The \emph{e-nose cascades} answer each question alone. They fine-tune Qwen3.5-4B with each sniff written as text: the raw sensor numbers, or the odorants predicted by SmellNet-Transformer or -LSTM~\cite{feng2025smellnet} as in See \& Sniff~\cite{kim2026seesniff}, or by the sensor classifier of \model.
\emph{Sniff-kNN memory} reads the same stream with the encoder alone, averaging each sniff's posterior with its 16 nearest earlier sniffs and the labels of a recognized food batch; \emph{+ visual evidence} adds the visual evidence of 48 such neighbors.
Both use our reader (\cref{sec:supp-baselines,sec:supp-seeds}).

\subsection{Comparison and evaluation}
\label{sec:main}

\noindent\textbf{Main results.}
As \cref{tab:gen_main} shows, \model with Qwen3.5-4B answers \textbf{86.3\%} [85.4, 87.2] of the questions.
It surpasses the best per-question cascade (74.2\%, with our encoder) by 12.1 points [10.7, 13.6] and Sniff-kNN memory (75.8\%) by 10.5 points [9.1, 11.9].
With the visual evidence of earlier questions, Sniff-kNN memory reaches 83.3\%: \model leads it by 3.0 points [1.9, 4.2], by 15.2 [12.8, 17.6] on unseen mixtures, and trails it by 2.9 [1.9, 3.8] on seen ones.
The gain is largest \textbf{where single-sniff perception fails}: on unseen mixtures \model answers 76.0\%, against 45.9--49.2\% for the per-question cascades and 60.7\% for the best stream baseline (sets never in training: \cref{sec:supp-stream}).
It leads on four of the five abilities, by 0.9 (comparison) to 7.7 points (beyond-view reasoning), and on every task except SM, SS, and NA: on the single-odorant sniffs of SS and NA, pooling can add an odorant that a sniff does not contain (\cref{sec:supp-pertask}).
It stays 37 (HD) to 64 points (AP) above the best sensory-ablation control on every task (\cref{tab:supp_blind}; \cref{sec:supp-parts,sec:supp-qual}).

\begin{table}[t]
  \centering
  \footnotesize
  \setlength{\tabcolsep}{4pt}
  \caption{\textbf{Olfactory perception.} \emph{Exact set}: test sniffs whose odorants are identified exactly (\%); \emph{Cascade}: accuracy of the answers on the same mixtures. Upper rows: single-sniff e-nose encoders on windows of the test recordings; lower rows: the belief of \model on the sniffs of the test questions, a different sample and criterion (\emph{w/o stream}: our encoder under it; \cref{sec:supp-perception}).}
  \label{tab:perception}
  \begin{tabular}{@{}l r r r r@{}}
    \toprule
    & \multicolumn{2}{c}{\textbf{Exact set} (sniffs)} & \multicolumn{2}{c}{\textbf{Cascade} (QA)} \\
    \cmidrule(lr){2-3}\cmidrule(lr){4-5}
    \textbf{Encoder} & Seen & Unseen & Seen & Unseen \\
    \midrule
    Ours & \textbf{84.3} & \textbf{6.3} & \textbf{87.3} & 47.1 \\
    SmellNet-Transformer~\cite{feng2025smellnet} & 37.7 & 0.9 & 86.1 & 45.9 \\
    SmellNet-LSTM~\cite{feng2025smellnet} & 38.3 & 3.6 & 83.3 & \textbf{49.2} \\
    See \& Sniff~\cite{kim2026seesniff} & 23.2 & 3.0 & \na & \na \\
    \midrule
    \model w/o stream & 64.7 & 0.4 & 86.0 & 48.2 \\
    \quad + sniff grouping, gate & 72.3 & 32.2 & 89.7 & 70.9 \\
    \rowcolor{oursc}\model (full) & \textbf{74.7} & \textbf{38.4} & \textbf{91.3} & \textbf{76.0} \\
    \bottomrule
  \end{tabular}
  \vspace{-10pt}
\end{table}

\vspace{2pt}
\noindent\textbf{Perception is the bottleneck.}
No single-sniff encoder identifies the exact odorants of more than 6.3\% of the sniffs of unseen mixtures (\cref{tab:perception}), so their cascades answer 45.9--49.2\% there.
The belief of \model is exact on 38.4\% of them in the test questions, and its answers follow.
Given the true odorant sets, the reader answers 98.5\%, and zero-shot with the true composition Qwen3.8-27B answers 72.8\%; zero-shot models without the image or the smell answer 31.6--33.7\% (\cref{sec:supp-oracle}, \cref{tab:supp_zeroshot}).

\begin{figure}[t]
  \centering
  \includegraphics[width=\linewidth]{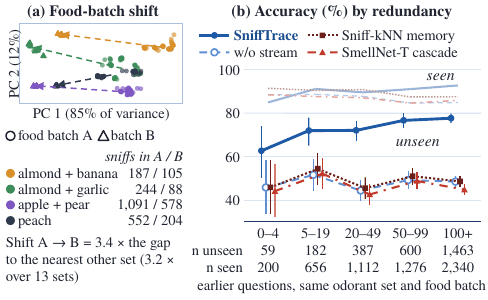}
  \caption{\textbf{Food-batch shift and the value of the stream.}
(a)~Training sniffs of four odorant sets in two food batches (PCA): the centroids move by \textbf{more than three times the gap to the nearest other set}.
(b)~Accuracy by the number of earlier questions that share a sniff's odorant set and food batch, on unseen (95\% intervals) and seen mixtures (light; \cref{tab:supp_redundancy}).}
  \label{fig:analysis}
  \vspace{-10pt}
\end{figure}

\subsection{Ablation studies and analysis}
\label{sec:ablation}

We ablate each part of the OBF with Qwen3.5-4B (\cref{tab:gen_ablation}, \cref{tab:supp_ablation}); the reader is unchanged.

\noindent\textbf{Impact of the stream.}
Without the stream, \model scores 73.7\%, on a par with the cascade that uses the same encoder ($-0.5$ [$-1.4$, 0.3]).
Stream-based inference improves accuracy by \textbf{12.6 points} [11.2, 14.0].
The gain grows with the number of earlier questions that share the odorant set and food batch of a sniff (\cref{fig:analysis}b): on unseen mixtures, from 62.7\% with at most four such questions to 77.7\% with 100 or more, while the other models stay at 43--54\% in every bin (\cref{tab:supp_stream,tab:supp_redundancy}).

\noindent\textbf{Impact of hierarchical sniff grouping.}
Without the labeled batches in the inventory, accuracy falls by 8.6 points [7.7, 9.6], mostly on seen mixtures ($-10.5$).
With $G_0$ as the sole prior, accuracy falls by 2.4 points [1.6, 3.1].

\noindent\textbf{Impact of the familiarity gate.}
With the causal belief alone, \model is strictly online like the Sniff-kNN baselines: it scores 81.9\% ($-4.4$ [3.6, 5.2]) and 67.0\% on unseen mixtures ($-9.0$), against 83.3\% and 60.7\% for Sniff-kNN memory with visual evidence.

\noindent\textbf{Impact of the associative context.}
The learned residual adds 2.7 points [2.0, 3.5], and 5.1 points on unseen mixtures (\cref{sec:supp-perception}).

\begin{figure}[t]
  \centering
  \includegraphics[width=\linewidth]{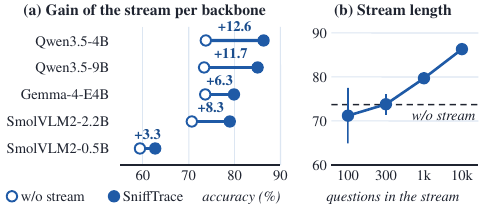}
  \caption{\textbf{Generalization of \model.}
  (a)~Main accuracy without and with the test stream on five backbones (number: gain in points; \cref{sec:supp-bb}).
  (b)~Main accuracy on sub-streams of 100, 300, and 1,000 questions (ten random draws each; bars: standard deviation) and on the full stream; dashed: w/o stream (\cref{sec:supp-stream}).}
  \label{fig:generalization}
  \vspace{-5pt}
\end{figure}

\label{sec:robustness}
\noindent\textbf{Generalization and robustness.}
The stream helps \textbf{every backbone} (\cref{fig:generalization}a): it adds 11.7, 6.3, 8.3, and 3.3 points on Qwen3.5-9B, Gemma-4-E4B, SmolVLM2-2.2B, and SmolVLM2-0.5B (\cref{sec:supp-bb}).
Qwen3.5-9B scores 1.3 points [0.5, 2.1] below Qwen3.5-4B.
The result is stable over four stream orders (86.0--86.3\%) and three reader seeds (86.5\% $\pm$ 0.2; \cref{sec:supp-seeds}).
Accuracy grows with the stream (\cref{fig:generalization}b): on ten random sub-streams each of 100, 300, and 1,000 questions it reaches 71.2, 73.8, and 79.7\%, against 74.6, 74.8, and 73.7\% without the stream; below 1,000 questions the gated belief alone is more accurate (\cref{sec:supp-stream}).
\begin{table}[t!]
  \centering
  \scriptsize
  \setlength{\tabcolsep}{2.3pt}
  \caption{\textbf{Robustness on \vis} (Qwen3.5-4B, accuracy \%): corrupted twins of test images at three levels (\cref{tab:supp_hand_calib}, \cref{sec:supp-corrupt}); \emph{Clear}: the same questions on the clear images.}
  \label{tab:gen_robust}
  \begin{tabular}{@{}l r rrr rrr r rrr@{}}
    \toprule
    & & \multicolumn{3}{c}{\textbf{Dark}} & \multicolumn{3}{c}{\textbf{Haze}} & & \multicolumn{3}{c}{\textbf{Occlusion}} \\
    \cmidrule(lr){3-5}\cmidrule(lr){6-8}\cmidrule(l){10-12}
    & Clear & 1 & 2 & 3 & 1 & 2 & 3 & Clear & 1 & 2 & 3 \\
    \midrule
    \model & \textbf{87.6} & \textbf{85.4} & \textbf{81.2} & \textbf{71.0} & \textbf{87.1} & \textbf{78.0} & \textbf{71.0} & \textbf{89.1} & \textbf{88.6} & \textbf{87.8} & \textbf{80.3} \\
    \quad w/o stream & 76.9 & 77.1 & 72.1 & 63.7 & 77.5 & 68.5 & 65.5 & 77.0 & 77.5 & 76.6 & 70.2 \\
    \bottomrule
  \end{tabular}
  \vspace{-10pt}
\end{table}

The gain of the stream \textbf{survives image corruption} (\cref{tab:gen_robust}): on \vis (one corrupted question in a clear stream) it stays between 5.5 and 11.2 points at every level of darkness, haze, and occlusion.
It also holds on three other backbones in 26 of 27 cells and fades on SmolVLM2-0.5B (\cref{tab:supp_robust_bb}).
With the sniffs of every question swapped for those of another, \model answers 38.2\%, and with a belief that names no odorant set 38.3\% (chance: 33.3\%); its accuracy rises from 65.7 to 99.6\% with the probability the belief gives to the true set (\cref{sec:supp-corrupt,sec:supp-qual}).

\section{Conclusion and Future Work}
\label{sec:conclusion}

\noindent\textbf{Conclusion.}
We introduced \bench, a benchmark for reasoning about odor sources using real olfactory measurements, with controlled hidden sources and answers balanced with respect to each modality.
Using \bench, we identified perception as the bottleneck and designed \model, whose \modBulb infers each sniff's odorants from other sniffs in its batch and whose \modCOR answers from that belief; it answers 86.3\% against 74.2\% for the best per-question model, and 76.0\% against at most 60.7\% on unseen mixtures.

\noindent\textbf{Limitations and Future Work.}
The sniffs were not recorded in the pictured scenes, so amount, distance, occlusion, and plume dynamics~\cite{dennler2026plumes} do not change a sniff, and \bench covers twelve foods and one sensor array.
The full model uses the entire unlabeled test stream and requires repeated batch observations; under strictly online inference, it achieves 81.9\%.
Future work includes multimodal data collection in real environments, e-nose design for spatial olfactory reasoning, and better belief inference for short streams and three-odorant mixtures (data statement: \cref{sec:supp-data}).

\end{document}